%% file: main.tex
\documentclass[sigconf, nonacm]{aamas}

\usepackage{balance} %

\input{macros}

\makeatletter
\gdef\@copyrightpermission{
  \begin{minipage}{0.2\columnwidth}
   \href{https://creativecommons.org/licenses/by/4.0/}{\includegraphics[width=0.90\textwidth]{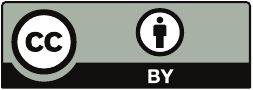}}
  \end{minipage}\hfill
  \begin{minipage}{0.8\columnwidth}
   \href{https://creativecommons.org/licenses/by/4.0/}{This work is licensed under a Creative Commons Attribution International 4.0 License.}
  \end{minipage}
  \vspace{5pt}
}
\makeatother

\setcopyright{ifaamas}
\acmConference[AAMAS 2027]{Proc.\@ of the 26th International Conference
on Autonomous Agents and Multiagent Systems (AAMAS 2027)}{3--7 May 2027}{Hanoi, Vietnam}{M.~Baldoni, F.~Fang, W.~Yeoh, N.~Yorke-Smith (eds.)}
\copyrightyear{2027}
\acmYear{2027}
\acmDOI{}
\acmISBN{}

\acmSubmissionID{2332}

\submissionType{Research Paper Track}

\title{Modelling Trust through Interaction: \\ Value-Based Reasoning for Trust Evaluation}

\author{Filip Cano}
\affiliation{
  \institution{Institute of Science and Technology Austria}
  \city{Klosterneuburg}
  \country{Austria}}

\author{Tomasz Zurek}
\affiliation{
  \institution{Maria Curie-Sklodowska University}
  \city{Lublin}
  \country{Poland}}

\author{Thomas A. Henzinger}
\affiliation{
  \institution{Institute of Science and Technology Austria}
  \city{Klosterneuburg}
  \country{Austria}}

\begin{abstract}
Trust in multi-agent systems is often represented as a single reputation score, obscuring its task-dependent, relational, and belief-based nature. This paper introduces a formal framework for modelling trust through repeated interactions under partial observability. The framework distinguishes trust, understood as a trustor’s evolving belief, from trustworthiness, represented through three latent dimensions: competence, benevolence, and integrity. The interaction process is formulated as a partially observable stochastic game, with Bayesian filtering used to update agents’ beliefs after each observation. An illustrative delegation scenario demonstrates how observed refusal changes beliefs about the trustee’s values and benevolence. The proposed framework provides a multidimensional, task-sensitive basis for trust-aware collaborative decision-making among artificial agents.
\end{abstract}


\newcommand{\BibTeX}{\rm B\kern-.05em{\sc i\kern-.025em b}\kern-.08em\TeX}

\begin{document}

\maketitle

\section{Introduction}
Trust is not just a property of an agent. It arises in an interaction, when a trustor asks, delegates, or otherwise relies on a trustee. Trust can be understood on different levels of abstraction: it can be seen as a mental state, as a decision, and a concrete action \cite{castelfranchi2010}. In such interaction, the trustor forms a belief about whether to trust or not (mental state), decides whether to trust the trustee or not (decision), and acts upon this decision by establishing a reliance relation with the trustee (action).
Trust is, therefore, dependent on the trustor's belief about the trustee in a particular situation.

Trustworthiness, in contrast, is a property of the trustee, that models the characteristics of an agent that would make another agent trust it in a particular situation. While trustworthiness is intrinsic to the agent rather than the interaction, it is still task- and relation-dependent. An agent can be trustworthy for one task and not for another. Similarly, an agent may have a good predisposition towards one agent and not towards another.

Following classical trust theories in the social science literature~\cite{mayer95,castelfranchi2010},
trustworthiness is characterized by three dimensions: competence, benevolence, and integrity\footnote{This sometimes referred in the literature as the ABI model of trustworthiness, short for ``ability, benevolence, and integrity'' \cite{sondern2024}}.
\emph{Competence} is the agent's technical capability to complete a task. 
\emph{Benevolence} is the trustee's willingness to favour the trustor, up to even absorbing negative value in order to complete the trustor's task.
\emph{Integrity} is the trustee's relation to values, and has two sub-dimensions: relational and intrinsic.
Relational integrity refers to the value alignment between two agents. 
Intrinsic integrity, in contrast, refers to the consistency of an agent's behaviour with a stable value profile.

\subsection*{Interaction dynamics}

\begin{figure}[t]
    \centering
    \includegraphics[width=0.9\linewidth]{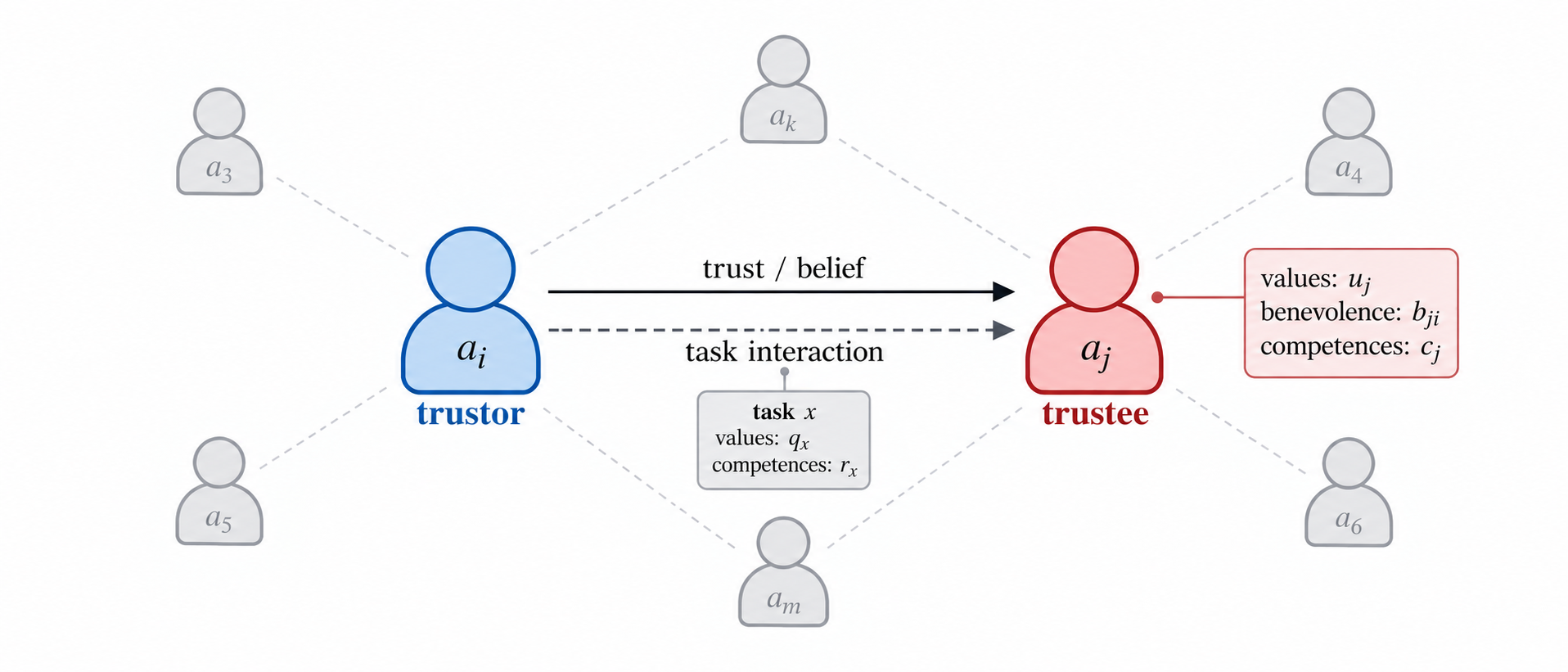}
    \caption{Trust relation between the trustor and the trustee}
    \label{fig:agents-diagram}
\end{figure}

In this paper, we propose a formal framework for modelling trust and trustworthiness in multi-agent interactions, with partially observable dynamics.
The model is designed for repeated multi-agent interaction in which agents observe one another over time. At each interaction, one agent (the trustor) asks another agent (the trustee) to perform a task. 
As a trustee, an agent can refuse a task, try but fail, or try and succeed.
Each agent is defined by a set of latent characteristics, and both task acceptance and successful completion are probabilistic events, that happen with a probability determined by the latent characteristics of the trustee. We model three different types of latent characteristics, in line with the three dimensions of trustworthiness: competences, benevolence, and values, each as a vector of a fixed dimension, with values ranging between 0 and 1 (see figure \ref{fig:agents-diagram} for illustration). 

A task is defined by the values it promotes and the competences it requires. 
At a high level, to accept or refuse a task, the trustee balances its benevolence towards the trustor with the alignment of the task with its own values. Once accepted, the trustee completes it successfully depending on the difference between its own competence, and the competences required for the particular task.

Each agent has only full knowledege of its own latent characteristics, can infer the latent charcteristics of other agents only by observing the results of their interactions, and the results of said interactions are probabilistic. Therefore, the natural modelling tool is a partially observable Markov decision process (POMDP) when considering the choices of a single agent, and more generally a multi-agent partially observable stochastic game (POSG) when considering multiple agents, each with its own strategy.

The results of an interaction generate observations that give different kinds of evidence to the trustor and the other observing agents about the trustee's latent characteristics.
Acceptance or refusal of a task generates evidence about the trustee's values and benevolence towards the trustor. Once accepted, failure or success give evidence about the trustee's competence.
Apart from that, the choice that a trustor has of which trustee to rely on for a particular task can also give information about the value alignment that the trustor perceives of the trustee.

\subsection*{Belief updates}

Since an agent does not have access to the latent characteristics of other agents, the best alternative is to have a prior belief in the form of a probability distribution over the possible characteristics. Under such an assumption, each interaction can be seen as a Bayesian experiment, and the result can be used to update the belief that other agents have about the trustee's latents via standard Bayesian belief update. 

We propose this as a learning model and study a tractable approximation in which each latent characteristic is characterized by an independent Beta distribution. To maintain the belief of the latents in the same form, we propose to project the resulting posterior distribution after each belief update to the closest product of independent Betas.

We study how this gives a tractable and useful approximation. 
We show that, under the stated assumptions, acceptance-related characteristics and competences remain independent through belief updates. We also prove monotonicity of task-specific acceptance and competence scores: acceptance and success shift their respective scores upwards, while refusal and failure shift them downwards. For individual values, benevolence, and competences, we characterise the covariance conditions giving corresponding directional updates.

Finally, we study long-term belief dynamics. 
Under a regular observation regime, we give necessary and sufficient rank conditions for learning the true latent characteristics. These conditions concern the tasks actually selected and observed, as simply random task sampling and greedy partner selection alone do not necessarily ensure learning. We also characterise when intrinsic integrity converges to one, and under which conditions the moment-matched Beta projection preserves convergence of the true posterior distributions.

\section{Theoretical background}\label{sec:theory}

In this section, we explain the social science and psychological background of our model of trust. The theoretical background of our work lies mainly in the works of Castelfranchi and Falcone \cite{castelfranchi2010} and R. Mayer \cite{mayer95}. The authors of \cite{castelfranchi2010} distinguish trust, a property of the trustor, from trustworthiness, a property attributed to the trustee. Since trustworthiness is always assessed by the trustor, it remains subjective and relational. According to their model, trust is built upon perceived trustworthiness together with factors such as the trustor's disposition and available evidence.
Meyer et al. \cite{mayer95} identify competence, benevolence, and integrity as the principal dimensions of trustworthiness. %
Since the decision of trust is rooted in the evaluation of trustworthiness of the trustee, the key element is to define its components. Unfortunately, although there is agreement concerning general definitions, there is no consensus concerning the representation and operationalisation of these concepts. For the sake of this research we represent components of trustworthiness basing on following ideas: 
\begin{itemize}
    \item Competence, also referred to as ability, is one of the components of trustworthiness. Competence is usually defined as the potential ability of a trustee to efficiently perform a given task \cite{delijoo}. Competence is usually domain specific, i.e. a trustee can be competent in one specific domain, but incompetent in another \cite{poon2013effects}.
    \item Benevolence in \cite{mayer95} is defined as follows: \textit{The extent to which a trustee is believed to want to do good to the trustor, aside from an egocentric profit motive.} %
    In other words, benevolence can be seen as the willingness of the trustee to sacrifice something what is important for him/her. Although such a definition explains the phonomenon well, it does not describe what a trustee is willing to sacrifice. %
    In this paper, following \cite{lalieu2025}, the evaluation of benevolence will be representd by a willingness to sacrifice values which are important for an agent.
    \item Integrity is typically defined twofold. Some authors  define it as the perception by the trustor that the trustee adheres to a set of principles acceptable to the trustor \cite{barki2015,mayer1999,mcfall1987}, but it is worth mentioning that some authors \cite{mayer95,mcknight} instead of integrity use term predictability, which can be seen as a coherence of trustee's principles (declarations) and his/her behaviour. Such a dual view on integrity enforces us to include both approaches into our model. The first type of integrity we will call a relational integrity, while the second type (predictability or consistency of trustee's behaviour) we will call an intrinsic integrity. 
    Similarly to the concept of benevolence, we use values to represent the concept of integrity. In the first meaning of integrity, we may say that trustee seems to be integer to trustor if they have similar values systems (they aim at promoting similar values, to similar extents), while second meaning of integrity (the consistency of behaviour) can be represented as the consistency of past decisions in the light of values (someone is integer if he/she made decisions which promote similar values).
\end{itemize}
Trust in the Castelfranchi and Falcone view \cite{castelfranchi2010} is a complex concept that exists on different layers of abstraction: a mental attitude of the trustor, a decision made by the trustor, and the trustor's action. In our work, following the multi-layered meaning of the concept, we intentionally do not introduce any direct measure of trust, but we embed it into the evaluation of the probability of success (note that we do not understand trust as a probability, but rather that probability is evaluated on the basis of trust understood as a mental attitude), which will be the basis for the agent's trust-based decision and, further, action.

\section{Modelling Agents for Trustworthiness}\label{sec:agents}
In this section, we define the basic building blocks of our framework.

Let $\N=\{1,\ldots,n\}$ be a finite set of agents. Let
$\V=\{v_1,\ldots,v_d\}$ and $\C=\{\gamma_1,\ldots,\gamma_m\}$ be a finite set of value dimensions and competence dimensions, respectively. A value dimension may represent human life, animal welfare, money, fairness, safety, loyalty, autonomy, or another consideration relevant to the application. The model does not separate moral, practical, and social values. It only assumes that each agent assigns an importance to each dimension.

\subsection{Latent Agent Characteristics}

Agent $j$ has latent type $\theta_j=(u_j,c_j,b_j)$, where
\begin{itemize}[leftmargin=2em]
    \item $u_j\in[0,1]^d$ is the value vector of agent $j$;
    \item $c_j\in[0,1]^m$ is the competence vector of agent $j$;
    \item $b_j\in[-1,1]^n$ is the benevolence vector of agent $j$.
\end{itemize}

The coordinate $u_{j\nu}$ records the importance that agent $j$ assigns to value $v_\nu$. A coordinate close to $1$ means that the value matters strongly to the agent. A coordinate close to $0$ means that the agent is nearly indifferent to it.

The coordinate $c_{jh}$ records the capability of agent $j$ along competence dimension $\gamma_h$. Competence is domain specific. The vector representation allows a task to require one competence or a combination of competences, without separating ability into skills, knowledge, and resources.

Benevolence is relational. The coordinate $b_{ji}$ measures how willing agent $j$ is to absorb negative value in order to benefit agent $i$. Positive values represent willingness to make such a sacrifice. Negative values represent hostility or a higher threshold for accepting a task for $i$. We set $b_{jj}=0$.

\subsection{Tasks and Their Value Impact}

A task is a tuple $x=(q_x,r_x)$, where $q_x\in[-1,1]^d$ is its value-impact vector and $r_x\in[0,1]^m$ is its competence-requirement vector. 
We assume that each task is strictly non-trivial, meaning that there is at least one competence requirement that satisfies $r_{xh} > 0$.

The sign of $q_{x\nu}$ gives the direction of the effect on value $v_\nu$, while $|q_{x\nu}|$ gives its strength. The coordinate $r_{xh}$ gives the required level of competence $\gamma_h$.
The value of task $x$ for agent $j$ is
\begin{equation}
	\label{eq:task-value}
 V_j(x)=\langle u_j,q_x\rangle
=\textstyle\sum_{\nu=1}^d u_{j\nu}q_{x\nu}.
\end{equation}
A positive value means that the task promotes values that matter to the agent. A negative value means that it conflicts with such values. This representation also permits trade-offs between value dimensions. 

\subsection{Relational Integrity}
The value alignment between trustor $i$ and trustee $j$ is defined by 
\[
    I^{\mathrm{rel}}(i,j)
    =1-\frac{\lVert u_i-u_j\rVert_2}{\sqrt d}.
\]
This quantity lies in $[0,1]$. It is close to $1$ when the agents assign similar importance to the value dimensions and close to $0$ when their profiles are far apart. A trustor may use its belief about $I^{\mathrm{rel}}(i,j)$ when selecting a trustee.

Intrinsic integrity is not a coordinate of $\theta_j$. It is attributed only from interaction history: an observer regards a trustee as intrinsically consistent when a stable value profile continues to explain its decisions across tasks. Sections~\ref{sec:update} and~\ref{sec:beta} describe how this evidence is accumulated.

\section{A Common Model of Interaction for Partially Observable Dynamics}\label{sec:interaction}

The agents share a generative model of delegation. They know the form of the model and the task description, while they may hold different beliefs about the latent types of other agents. At time $t$, trustor $i$ asks trustee $j$ to perform task $x$. Conditional on this request, the observable outcome is $o_t\in\{\mathrm{refuse},\mathrm{fail},\mathrm{success}\}$.

A refusal means that the trustee does not accept the task. Failure and success both imply acceptance; they differ in whether the task is completed.

The repeated interaction can be embedded in a POSG
\[
G=\langle \N,\Sspace,\{\Aspace_i\}_{i\in\N},T,
\{\Ospace_i\}_{i\in\N},Z,\{R_i\}_{i\in\N},\gamma\rangle.
\]
A simple state is $s_t=(\X_t,\theta_1,\ldots,\theta_n)$,
where $\X_t$ is the set of available tasks. The latent types may be stable while tasks and observable histories evolve. Rewards and trustee-selection policies are application dependent. The delegation model below supplies the transition and observation likelihood associated with one request.

\subsection{Acceptance}

Once asked, trustee $j$ evaluates the task using its own values and its benevolence toward trustor $i$. Let $D_j(i,x)=V_j(x)+b_{ji}$.
We call this quantity the \emph{acceptance drive}, and it is what determines whether the trustee accepts or refuses the task.
In a deterministic version, the trustee accepts whenever  $D_j(i,x)\geq0$. 
To represent hesitation and unmodelled factors, we use the stochastic version
\begin{equation}
\label{eq:acceptanceprob}
    p_{\mathrm{acc}}(i,j,x)
    =\sigmoid\!\left(\beta_A D_j(i,x)\right),    
\end{equation}
where $\sigmoid(z)=1/(1+e^{-z})$ and $\beta_A>0$ controls the sharpness of the decision. If the task is positive for the trustee, it tends to be accepted. A negative task may still be accepted when benevolence toward the trustor is sufficiently high.

\subsection{Technical Success}

Conditional on acceptance, success depends on the trustee's competences and the task requirements. 
For a task $x$, the relative competence weight of competence dimension $h$ is
\[
    \omega_{xh}=\frac{r_{xh}}{\sum_{g=1}^m r_{xg}}
\]
and the success factor is $s(j,x)=\textstyle\sum_{h=1}^m \omega_{xh}(c_{jh}-r_{xh})$.  
Since $s(j,x)\in[-1,1]$, a simple calibrated success probability is
\begin{equation}\label{eq:psucc}
    p_{\mathrm{succ}}(j,x)=\frac{1+s(j,x)}{2}.
\end{equation}
This probability is $1/2$ when the weighted competence exactly matches the weighted requirement, and it increases monotonically with competence. 

\subsection{Outcome Likelihoods}

Conditional on the request, the common observation model is
\[
\begin{aligned}
\Prob(o_t=\mathrm{refuse}\mid i,j,x,\theta_j)
    &=1-p_{\mathrm{acc}}(i,j,x),\\
\Prob(o_t=\mathrm{fail}\mid i,j,x,\theta_j)
    &=p_{\mathrm{acc}}(i,j,x)\bigl(1-p_{\mathrm{succ}}(j,x)\bigr),\\
\Prob(o_t=\mathrm{success}\mid i,j,x,\theta_j)
    &=p_{\mathrm{acc}}(i,j,x)p_{\mathrm{succ}}(j,x).
\end{aligned}
\]
The three probabilities sum to one. A refusal provides evidence about the trustee's values and benevolence. Failure and success provide the same acceptance evidence and additional evidence about competence.

\subsection{Belief Distributions}
Since only agent $j$ has access to its latent characteristics $\theta_j$, the rest of the agents -- in particular, the trustor -- can only model the trustee with uncertainty. 
The natural way to model this phenomenon is by giving each of the agents a belief about the others,
i.e., a probability distribution $\pi_{i,j}^t \in \Delta([0,1]^d\times [0,1]^m\times [-1,1]^n)$ that represents the best guess agent $i$ has about $\theta_j$.
For example, for agent $i$, the probability that trustee $j$ both accepts and completes task $x$ is
\begin{align}
	\label{eq:prob-success}
\Prob_i^t(\mathrm{success}\mid j,x)
& = \E_{\pi_{i,j}^t}[p_{\mathrm{acc}}(i,j,x)p_{\mathrm{succ}}(j,x)] \\
& = \int p_{\mathrm{acc}}(i,j,x)
p_{\mathrm{succ}}(j,x)
\pi_{ij}^t(\theta_j)\,d\theta_j.
\end{align}

\subsection{Partner Selection Strategies}\label{sec:partner-selection}
Up until now, we have only modeled the outcomes of one task assignment, and the evolution of the relevant beliefs resulting from that outcome. 

For repeated interaction in a multi-agent setting, we want to model also the strategies for partner selection 
that different agents may have for the task available. Suppose there is a distribution of tasks $\mathcal X\in \Delta([-1,1]^d\times [0,1]^m)$, and agent $i$ samples one task $x\sim \mathcal X$ and, as a trustor, has to decide to which agent to trust the completion of the task.

The trustor chooses to trust the agent that has the highest probability to succeed, provided they are aligned enough in their values. For a chosen alignment threshold $\tau\in [0,1]$, the set of acceptable agents for trustor $i$ is $\mathcal J_i^t=\{j\ne i:\E_{\pi_{ij}^t}[I^{\mathrm{rel}}(i,j)]\geq\tau\}$.
The partner selection strategy can be formalized as
\begin{equation}
	\rho_i(x) = \arg\max_{j\in \mathcal J_i^t} \E_{\pi_{i,j}^t}[p_{\mathrm{acc}}(i,j,x)p_{\mathrm{succ}}(j,x)]
\end{equation}

This is what other agents can use as their best guess over the trustee's behaviour. %

\section{Bayesian Belief Update}\label{sec:update}
As agent $i$ observes the results of interactions of agent $j$, it can use the information to adjust it belief about agent $j$'s latent characteristics. This is done by a standard Bayesian belief update mechanism.
Considering at step $t$ the distribution $\pi_{i,j}^t$ as the prior, after observing outcome $o_t$ from a request $(i,j,x_t)$, the updated belief becomes
After observing outcome $o_t$ from a request $(i,j,x_t)$, standard Bayesian filtering gives
\begin{equation}
\label{eq:belief-update}
\pi_{ij}^{t+1}(\theta_j)
=
\frac{
	\Prob(o_t\mid i,j,x_t,\theta_j)\,\pi_{ij}^{t}(\theta_j)
}{
	\int \Prob(o_t\mid i,j,x_t,\vartheta)\,\pi_{ij}^{t}(\vartheta)\,d\vartheta
}.
\end{equation}

The belief distribution $\pi_{i,j}^t$ can be in principle anything, 
and keeping track of it through the belief updates as defined in Eq.~\ref{eq:belief-update}
can quickly become intractable.

\subsection{Modelling Beliefs with Beta Distributions}\label{sec:beta}
To allow for a tractable treatment of belief tracking, 
we propose modelling beliefs as products of independent Beta distributions. 
Values and competences already lie in [0,1], and benevolences can be placed in the same domain with the transformation
\[
z^b_{ji}=\frac{b_{ji}+1}{2}\in[0,1],
\qquad b_{ji}=2z^b_{ji}-1.
\]
It is therefore natural to represent each scalar characteristic by a Beta distribution: 
\[
U_{j\nu}\sim\mathrm{Beta}(a^u_{j\nu},b^u_{j\nu}), \quad
C_{jh}\sim\mathrm{Beta}(a^c_{jh},b^c_{jh}),\quad
Z^b_{ji}\sim\mathrm{Beta}(a^b_{ji},b^b_{ji}).
\]

The Beta family is supported on the required interval, admits increasing, decreasing, unimodal, and U-shaped densities, and separates the mean from the concentration of a belief. A product of Beta marginals gives a compact approximation to $\pi_{ij}^t$.

The interaction likelihood is not conjugate to this family. Acceptance contains a sigmoid of a linear combination of values and benevolence. Failure and success also combine acceptance with competence. Consequently, the exact posterior
\[
\pi_{ij}^{t+1}(\theta_j)
\propto
\Prob(o_t\mid i,j,x_t,\theta_j)\,
\widehat\pi_{ij}^{t}(\theta_j)
\]
is generally neither a product distribution nor Beta in its marginals. In particular, a refusal couples values and benevolence because either can explain the observation.

\subsection{Belief Projection after Update}

To retain a fixed-size belief state, we project each exact marginal posterior back to the Beta family. Let $z\in[0,1]$ be one scalar characteristic and let its exact posterior marginal have mean and variance 
$\mu_z^+=\E[z\mid h_i^{t+1}]$, $v_z^+=\Var(z\mid h_i^{t+1})$.
The Beta distribution with the same two moments has parameters
\[
\lambda_z
=\frac{\mu_z^+(1-\mu_z^+)}{v_z^+}-1, \quad
a_z^+=\mu_z^+\lambda_z,
\quad
b_z^+=(1-\mu_z^+)\lambda_z.
\]
This formula applies when $0<\mu_z^+<1$ and $0<v_z^+<\mu_z^+(1-\mu_z^+)$. Boundary or nearly deterministic cases can be handled by a small numerical regularization.

The projection preserves each marginal mean and variance, but it is not an exact conjugate update. 
Its advantage is that every agent can continue filtering with a constant number of parameters per latent characteristic.

\section{Intrinsic Integrity}
Intrinsic integrity refers to an agent having an apparent stable set of values over time.
This can be inferred by external observers from the outputs of task assignment.

From an observer's point of view, intrinsic integrity is high when acceptance and refusal of decisions, which is based on value alignment, remains predictable over time in a manner according to the trustee's values. 

For a given task $x$, we can define
\[
I_i^{\mathrm{int},t}(j;x)
=
1-4\sum_{\nu=1}^d
\chi_{x\nu}\Var_i^t(U_{j\nu}),
\qquad
\chi_{x\nu}=\frac{|q_{x\nu}|}{\sum_\mu |q_{x\mu}|}.
\]
This is an observer-dependent measure, that each agent derives from its own beliefs about the other agents. 
Although we work under the assumption that each agent has access to the same observations, the evaluation of intrinsic integrity as an aggregation of variances over the believed values does depend on the priors.
A trustor that has a very certain belief about a trustee's values and observes a sequence of outcomes that aligns with said belief would evaluate the trustee as having high intrinsic integrity.
However, for the same trustee, a third agent that observes the same interaction but has a very different prior belief would see the same sequence of decisions as inconsistent with the prior believed behaviour of the trustee, leading to an evaluation of low intrinsic integrity.

\section{Illustrative Example}\label{sec:example}
We illustrate our constructions considering the interaction between two agents, Alice (the trustor), and Bob (the trustee).
Alice asks Bob to buy meat for dinner. There are two value dimensions, $v_1:\text{ animal welfare}$, 
$v_2:\text{ helping a friend}$,\\
and two competence dimensions, $\gamma_1:\text{ shopping accuracy}$,
 $\gamma_2:\text{ reliable delivery}$.
The task is
\[
    q_x=(-0.9,0.7),
    \qquad
    r_x=(0.6,0.5).
\]
Alice's values are $u_A=(0.3,0.8)$. We condition on Alice having selected Bob; relational integrity is relevant to that selection, while the following observation updates Alice's model of Bob.

Alice begins with independent beliefs
\[
\begin{aligned}
U_{B1}&\sim\mathrm{Beta}(7,4),
&U_{B2}&\sim\mathrm{Beta}(11,9),\\
C_{B1}&\sim\mathrm{Beta}(17,3),
&C_{B2}&\sim\mathrm{Beta}(18,2),\\
Z^b_{BA}&\sim\mathrm{Beta}(6,4).
\end{aligned}
\]
Thus the mean effective benevolence is $\E[b_{BA}]=2(0.6)-1=0.2$. Let $\beta_A=5$. Numerical integration gives the prior predictive acceptance probability $\E[p_{\mathrm{acc}}(A,B,x)]\approx0.514$.

The competence weights are $(0.6/1.1,0.5/1.1)$, and the prior predictive probability of technical success conditional on acceptance is $\E[p_{\mathrm{succ}}(B,x)]\approx0.659$.

Under the factorized prior, the probability that Bob accepts and succeeds is therefore about $0.339$.

Suppose Bob refuses. The exact posterior over the characteristics involved in acceptance is
\[
\begin{aligned}
&\pi^+(u_{B1},u_{B2},z^b_{BA})\\
&\quad\propto
\left[1-\sigmoid\!\left(5(-0.9u_{B1}+0.7u_{B2}+2z^b_{BA}-1)\right)\right]\\
&\qquad\times
\mathrm{Beta}(u_{B1};7,4)
\mathrm{Beta}(u_{B2};11,9)
\mathrm{Beta}(z^b_{BA};6,4).
\end{aligned}
\]
This posterior is not factorized and its marginals are not Beta distributions. The refusal can be explained by stronger concern for animal welfare, weaker concern for helping, lower benevolence toward Alice, or a combination of these factors.

Table~\ref{tab:projection-example} reports the exact marginal moments and their moment-matched Beta projections. Competence is unchanged because no attempt took place.

\begin{table}[t]
\centering
\small
\begin{tabular}{@{}lccc@{}}
\toprule
Trait & Mean & Variance & Beta projection \\
\midrule
$U_{B1}$ & $0.666$ & $0.0173$ & $\mathrm{Beta}(7.91,3.97)$ \\
$U_{B2}$ & $0.536$ & $0.0117$ & $\mathrm{Beta}(10.83,9.38)$ \\
$Z^b_{BA}$ & $0.523$ & $0.0179$ & $\mathrm{Beta}(6.78,6.19)$ \\
\bottomrule
\end{tabular}
\caption{Moment projection after Bob refuses the task.}
\label{tab:projection-example}
\end{table}

The update raises Alice's estimate of Bob's concern for animal welfare and lowers her estimate of his benevolence toward her. Under the exact posterior, the predictive acceptance probability for the same task falls to approximately $0.343$. Replacing the exact posterior by the product of the three projected Betas gives approximately $0.348$. The close values in this example are not guaranteed in general. The projection preserves the first two marginal moments, while discarding the dependence between the explanations of refusal.

\section{Belief Update Guarantees}\label{sec:properties}
Due to space limitations, the paper presents only ideas and sketches of proofs. Details can be found in supplementary materials.
\subsection{Notation and Assumptions}

In this section, we study how the updates to belief distribution affect the different types of latent characteristics. For this section, it is useful to distinguish, for a trustee $j$, 
with latent characteristics $\theta_j = (u_j, c_j, b_j)$, the \emph{acceptance block}
$\eta_j=(u_j,b_j)$, and the \emph{competence block} $c_j$.

Let $x$ be a task, $q_x\in \R^d$ be its value profile, and 
$D_j(i,x)=\langle u_j,q_x\rangle+b_{ji}$ its acceptance drive when proposed by trustor $i$.
Recall from Eq.~\ref{eq:acceptanceprob} that the probability of accepting the task is given by 
$\pacc(i,j,x)=\sigma\!\left(\beta_A D_j(i,x)\right)$.

Conditional on the request $(i,j,x)$, the
outcome $o$, taking values in $\{\refuse,\fail,\suc\}$, has likelihood 
\begin{equation}
\label{eq:lik}
L_x(o\mid\theta_j)=
\begin{cases}
1-\pacc(i,j,x), & o=\refuse,\\[1mm]
\pacc(i,j,x)\bigl(1-\psucc(j,x)\bigr), & o=\fail,\\[1mm]
\pacc(i,j,x)\,\psucc(j,x), & o=\suc .
\end{cases}
\end{equation}
We write $\acc$ for the event $\{o\in\{\fail,\suc\}\}$ and
$\alpha_t=\ind[o_t\neq\refuse]$ for the acceptance indicator.

\begin{assumption}[Static types and block-factorised filtering]
\label{ass:prior}
In the initial belief, the acceptance and competence block are independent. That is, the initial belief factorises as
$\pi^0_{ij}(\theta_j)=\pi^0_{ij}(\eta_{ji})\,\pi^0_{ij}(c_j)$.
The history used to update this belief consists of observed requests to
$j$ and their outcomes under \eqref{eq:lik}. Conditional on this history,
the next request is chosen independently of $\theta_j$.
\end{assumption}

A policy based on the observer's own recorded information and independent
randomisation satisfies the request-independence condition. However,
another agent's choice based on private information need not satisfy it.
If requests or other observations provide additional information about
$\theta_j$, their likelihoods should be included in the update.

\subsection{Factorization}
\label{sec:fact}

Assumption~\ref{ass:prior} lets us view the acceptance and the competence blocks as independent parts of success throughout the whole dynamics.

\begin{lemma}[Likelihood factorisation]
\label{lem:fact}
For every request $(i,j,x)$ and every outcome $o$ there are functions $f^x_o:\Theta_\eta\to(0,1]$
and $g^x_o:[0,1]^m\to[0,1]$ with
\begin{equation}
L_x(o\mid\theta_j)=f^x_o(\eta_{ji})\;g^x_o(c_j),
\end{equation}
namely
$f^x_\refuse=1-\pacc$, $g^x_\refuse\equiv 1$;
$f^x_\fail=f^x_\suc=\pacc$, $g^x_\fail=1-\psucc$, $g^x_\suc=\psucc$.
\end{lemma}

Lemma~\ref{lem:fact} is elementary but it is the engine of this section: the three
results that follow are all consequences of it.

\begin{proposition}[Invariance of the block factorisation]
\label{prop:fact}
Suppose $\pi^t_{ij}(\theta_j)=\pi^t_{ij}(\eta_{ji})\pi^t_{ij}(c_j)$. Then for every
outcome $o_t$ the exact Bayes posterior factorises in the same way,
\begin{equation*}
\pi^{t+1}_{ij}(\eta_{ji})\propto f^{x_t}_{o_t}(\eta_{ji})\,\pi^t_{ij}(\eta_{ji}),
\qquad
\pi^{t+1}_{ij}(c_j)\propto g^{x_t}_{o_t}(c_j)\,\pi^t_{ij}(c_j).
\end{equation*}
\end{proposition}
This result follows directly from Lemma~\ref{lem:fact} and the application of Bayes' rule.
As a consequence, under Assumption~\ref{ass:prior} the factorisation \\$\pi^t_{ij}(\theta_j)=\pi^t_{ij}(\eta_{ji})\pi^t_{ij}(c_j)$ holds for every $t\geq 0$
and every realised history.

\begin{proposition}[Refusal is uninformative about competence]
\label{prop:refuse}
Under Assumption~\ref{ass:prior}, if $o_t=\refuse$ then
$\pi^{t+1}_{ij}(c_j)=\pi^t_{ij}(c_j)$ pointwise. 
\end{proposition}

Proposition~\ref{prop:refuse} is the formal content of the sentence
``competence is unchanged because no attempt took place'', 
and follows from combining Lemma~\ref{lem:fact} and Proposition~\ref{prop:fact}.

\begin{proposition}
\label{prop:anc}
Under Assumption~\ref{ass:prior}, the posterior over the acceptance block after an
accepted task does not depend on whether the task succeeded:
\begin{align*}
\pi^{t+1}_{ij}(\eta_{ji}\mid o_t=\fail)
 & =\pi^{t+1}_{ij}(\eta_{ji}\mid o_t=\suc) \\
& =\pi^{t+1}_{ij}(\eta_{ji}\mid \acc) \propto \pacc(i,j,x_t)\,\pi^t_{ij}(\eta_{ji}).
\end{align*}
\end{proposition}
This result formalizes the intuition that the probability of the trustee's accepting a task does not depend on the probability to succeed on the task.
Its proof relies on using Lemma~\ref{lem:fact} and Bayes' rule for belief update.

\subsection{Monotonicity}

Fix the request $(i,j,x)$ and condition throughout on the observer's
information immediately before its outcome. Every event used for
conditioning has positive predictive probability. The results concern exact Bayesian
posteriors before the Beta projection of Section~\ref{sec:beta}.

Write $A_x=\sigma(\beta_A D_x)$, where
$D_x=q_x^\top U+B$, and write $S_x$ for technical-success probability.
For $r_x\ne0$, the \emph{tested competence} is
$H_x=\omega_x^\top C$, so that
$S_x=(1+H_x-\omega_x^\top r_x)/2$.
We write $Z\fosd Z'$ when the law of $Z'$ \emph{first-order
stochastically dominates} the law of $Z$, that is, $\Prob(Z>z)\leq\Prob(Z'>z)$ for every $z\in\R$.
Equivalently, $F_Z(z)\geq F_{Z'}(z)$ for every $z$, where $F_Z$ and
$F_{Z'}$ are the cumulative distribution functions. The same order is
characterised by $\E[f(Z)]\leq\E[f(Z')]$ for every bounded
nondecreasing function $f$.
This implies the corresponding mean inequality for the bounded variables
considered here, but a comparison of means alone does not establish
stochastic dominance. Conditional expressions below denote posterior laws;
unconditioned expressions denote the current pre-outcome laws.

The first guarantee concerns the task-specific acceptance drive and tested
competence, each of which combines the traits relevant to its interaction stage.

\begin{proposition}[Stochastic dominance of evidenced propensities]
\label{prop:score-order}
Under Assumption~\ref{ass:prior}, the exact update satisfies
\[
 (D_x\mid\refuse)\fosd D_x\fosd (D_x\mid\acc).
\]
The accepted law is the same after success and failure. For $r_x\ne0$,
\[
 (H_x\mid\fail)\fosd H_x\fosd (H_x\mid\suc).
\]
The same orders hold for $A_x$ and $S_x$, respectively. Refusal leaves
the competence law unchanged. If $r_x=0$, every possible outcome leaves
that law unchanged.
\end{proposition}

Thus, acceptance weakly increases the probability that the acceptance drive
exceeds any given threshold, and success does the same for tested
competence; refusal and failure reverse the respective inequalities. These stochastic
orders need not survive moment-matched Beta projection, which preserves
marginal means and variances but not full distribution functions.

For individual traits, dependencies within each block prevent an
unconditional stochastic-order guarantee. The following result instead
characterises the directions of their posterior \emph{means}.

\begin{proposition}[Exact mean updates for individual traits]
\label{prop:trait-covariance}
Under Assumption~\ref{ass:prior}, let $a_x=\E[A_x]$,
$s_x=\E[S_x]$, and let $\Sigma$ be the current competence covariance
matrix. For $r_x\ne0$,
\begin{align*}
 \E[C_h\mid\suc]-\E[C_h]
   &=\frac{(\Sigma\omega_x)_h}{2s_x},\\
 \E[C_h\mid\fail]-\E[C_h]
   &=-\frac{(\Sigma\omega_x)_h}{2(1-s_x)}.
\end{align*}
For an acceptance trait $Z\in\{U_1,\ldots,U_d,B\}$,
\begin{align*}
 \E[Z\mid\acc]-\E[Z]&=\frac{\Cov(Z,A_x)}{a_x},\\
 \E[Z\mid\refuse]-\E[Z]&=-\frac{\Cov(Z,A_x)}{1-a_x}.
\end{align*}
The acceptance formula applies to either accepted outcome.
Consequently, a successful task does not lower the mean of any competence
coordinate exactly when $\Sigma\omega_x$ is componentwise nonnegative.
For another task $y$ with $r_y\ne0$, its mean technical-success
probability does not decrease exactly when $\omega_y^\top\Sigma\omega_x\ge0$.
\end{proposition}

Under the same assumptions, the stronger claim
$C_h\fosd(C_h\mid\suc)$ holds if and only if $\Cov(\ind[C_h>z],S_x)\geq0 $ for every $z\in\R$.
For an acceptance trait $Z$, the analogous condition for
$Z\fosd(Z\mid\acc)$ is $\Cov(\ind[Z>z],A_x)\geq0$ for every $z$.
The respective conditions also give the reversed stochastic orders after
failure and refusal. Unlike the mean conditions in
Proposition~\ref{prop:trait-covariance}, these require an inequality at
every threshold.
\section{Dynamics and Learning Guarantees}\label{sec:dynamics}
\subsection{Identifiability and Repeated Interaction}
We now study whether repeated observations recover the latent types.
Fix observer $i$, trustee $j$, and requester identities $K\subseteq\N\setminus\{j\}$.
Write $\theta=(u_j,c_j,(b_{jk})_{k\in K})$ for the characteristics to be learned,
$\theta^\star$ for their true values, and $\pi_t$ for their exact posterior.
For a recorded request $(k,j,x)$, set $a=(k,x)$ and
$\phi_a=(q_x,e_k)$, where $e_k$ is the coordinate vector indexed by $K$.

\begin{assumption}[Regular observation regime]\label{ass:learning}
Assumption~\ref{ass:prior} holds, types are fixed, and $\beta_A$ is known.
The true type is interior, and the prior has a continuous, strictly positive
interior density. Infinitely many requests to $j$ are observed, from a finite
catalogue. Each request type occurs either finitely often or with positive
lower frequency among these observations. Let $\mathcal R_\infty$ contain
those occurring infinitely often.
\end{assumption}

\begin{proposition}[Necessary and sufficient rank conditions]\label{prop:learning}
Under Assumption~\ref{ass:learning}, almost surely,
$\pi_t\Rightarrow\delta_{\theta^\star}$ if and only if
\[
 \operatorname{span}\{\phi_a:a\in\mathcal R_\infty\}=\R^{d+|K|},
 \qquad
 \operatorname{span}\{\omega_x:(k,x)\in\mathcal R_\infty\}=\R^m.
\]
When these conditions hold, posterior mass outside any neighbourhood of
$\theta^\star$ decreases exponentially in the number of observed requests.
\end{proposition}

The first condition separates values from benevolence towards each requester;
the second separates competences. They concern \emph{selected and observed}
tasks, not just the task distribution. The policy in
Section~\ref{sec:partner-selection} satisfies the proposition whenever it
generates this observation regime, but need not do so: exclusion by the
alignment threshold or persistent preference for another trustee can prevent
learning. Private interactions can identify $(u_j,c_j,b_{ji})$, not all of
$b_j$. Learning the whole type requires informative observations for every
requester, under the request-independence condition of
Assumption~\ref{ass:prior}.

\begin{corollary}[Integrity convergence]\label{cor:integrity-learning}
If the value marginal concentrates at $u_j^\star$, then
$\sup_{x:q_x\ne0}|1-I_i^{\mathrm{int},t}(j;x)|\to0$.
For a fixed task, convergence of its integrity score to $1$ is equivalent to
$\Var_i^t(U_{j\nu})\to0$ for every $\nu$ with $q_{x\nu}\ne0$.
\end{corollary}

\subsection{Exact Summaries and Recursive Beta Filtering}
Rescale benevolence to $[0,1]$, and let $\mathcal P\mu$ be the product of
moment-matched Beta marginals of a distribution $\mu$. We include boundary
limits and use no fixed variance floor.

\begin{proposition}[Moment preservation and concentration]\label{prop:projection-learning}
For every history, $\mathcal P\pi_t$ has the same coordinate means and
variances as $\pi_t$, and
\[
 \pi_t\Rightarrow\delta_{\theta^\star}
 \quad\Longleftrightarrow\quad
 \mathcal P\pi_t\Rightarrow\delta_{\theta^\star}.
\]
More generally, $\pi_t\Rightarrow\pi_\infty$ implies
$\mathcal P\pi_t\Rightarrow\mathcal P\pi_\infty$, not necessarily
$\mathcal P\pi_t\Rightarrow\pi_\infty$.
\end{proposition}

This result concerns projecting the \emph{full-history} posterior.
Let $\mathcal B_t$ denote its next Bayes update. The recursive filter
$Q_t=\mathcal P\mathcal B_tQ_{t-1}$ instead matches the moments of
$\mathcal B_tQ_{t-1}$, which need not equal those of $\pi_t$.
If $\pi_t\Rightarrow\delta_{\theta^\star}$, then
$Q_t\Rightarrow\delta_{\theta^\star}$ holds \emph{if and only if} its
coordinate mean and variance errors relative to $\pi_t$ vanish.
Thus moment matching alone does not establish recursive consistency.

\section{Discussion}
\subsection{Relations to the trust theory}
In this section we will focus on how our model represents the key features of the three components of trustworthienss. \\
\textbf{Competence}. Since competence is highly domain dependent \cite{poon2013effects}, we introduce a set of dimensions representing different competences for different tasks (each task may require different competence or a set of competences.) To simplify the model (and because it is difficult to obtain such a knowledge), we do not distinguish competence into skills, knowledge, and resources \cite{poon2013effects}.\\
\textbf{Benevolence}. In most of the papers, benevolence is treated as the degree to which trustee wants to be good to the trustor \cite{sondern2024,mayer95,mayer1999,hendriks2015}, but (except \cite{leeftink2025} on which our model is rooted) they fail to present how benevolence should be represented or operationalized.  Interestingly, \cite{hendriks2015} points out some specific behaviours related to benevolence (e.g. being moral, ethical, responsible, or considerate), but they do not discuss the relation between these behaviours and the benevolence. In our model, benevolence ($b_j$) represents the level to which a trustee $j$ can accept diminishing his/her values by accepting the delegation of trustor. Since values' impacts of different tasks can be different and values' importance can also be different, we are using $V_j(x)$ to evaluate whether the value impact of a delegateds task is within the limit defined by benevolece (trustee's value vector in $V_j(x)$ functions as a value importance weight vector). Such an understanding is consistent with the definition of benevolence discussed in section \ref{sec:theory}. \\
\textbf{Integrity}. As we mentioned before, the literature introduces two understandings of this term: relational \cite{barki2015,mayer1999,mcfall1987} and intrinsic \cite{mcknight} integrity. Unfortunately, to our knowledge there are no papers which operationalize these terms except \cite{leeftink2025}, where integrity is represented as an euclidean distance between trustor's and trustee's values (which is similar to our representation of relational integrity: Closer they are in terms of values, more aligned they are). We are using cosine similarity to represent this phenomenen, but other distance metrics can also be used. Intrinsic integrity represents consistency of trustee's behaviour. To evaluate consistency, again, we do not analyse decisions but their value impact. The agent is consistent if his/her behaviour aims at promoting similar (or the same) values. In our model we use variance of value impacts (relativised by value salience weights) of past actions as the measure of consistency. If agent's behaviour is consistent, then value impacts of his/her actions should have low variance,i.e. his behaviour supports similar values, to similar extent. %

\subsection{Relation to other computational trust models}
Although the problem of trust among artificial agents has been an object of research for a few years, there is no consensus on how to understand trust and what its main components are. In most approaches \cite{nobandegani2023,tykhonov2008,jaffry2013,parsons2012} trust is seen as a reputation-like concept expressed by one number. Such approaches do not take into consideration the complex nature of this phenomenon (including the evaluation of agent and task), which allows one to make a decision without a full knowledge about the environment. %
Chen et al. \cite{chen2015}, on the other hand, represent trust only binary (trustor trusts trustee or not), and they distinguish so-called myopic trust in which experience is limited to one step back (short-term memory). 

These drawbacks were discussed by Frey and Martinez \cite{frey2024}, who introduced a new way of representing trust in a multi-agent reinforcement learning-based system. Although their approach extends the reputation-based models, it is based on a particular and quite specific understanding of trust which reduces its role to learning to follow someone's else (trustee) behaviour.%
Although the model is claimed to simulate some important elements of mammal's neural mechanisms (the dopamine production, higher order conditioning), it ignores other trust-related phenomena, particularly at the social-interaction level.%

Trust was also modeled with the use of Hidden Markov Models (e.g. \cite{liu2012,elsalamouny2010}). In \cite{elsalamouny2010}, the authors introduce the HMM-based trust model to evaluate trust in systems exhibiting dynamic behaviour. This model avoids the ﬁxed behaviour assumption, which is considered the major limitation of simple Beta-update trust model. The above approach has been extended in \cite{liu2012}, where a HMM-based model of dynamic (changing over time) and context aware (taking into consideration additional information about agents) mechanism for evaluating trust in internet auctions has been introduced. 
Our model extends the above approaches by the usage of POSG to capture not only the behaviour of one agent but also to model complex relations including so-called \textit{theory of mind} when one agent reasons about the state of mind of the other agent.
The above mechanisms have a number of similar elements to our model (e.g, the dynamic character), but there are also some differences: firstly, they calculate the probability of success without taking into consideration the internal properties of potential trustees (competence, benevolence, and integrity-based trustworthiness evaluation); thus, it is less explainable than our approach. Secondly, the model from \cite{liu2012} is domain dependent, while we are introducing a general approach that can be adapted for many decision making situations. The interesting feature of \cite{liu2012}, which our model does not contain, is the contextual information about the agents (not directly from a game) which is used for training to better capture the personal features of agents. In our model we do not use contextual information, but instead of that, we have individual value profiles, benevolence levels, etc. representing every agent's own personality. %

Different approach to trust was discussed in \cite{he2026}, where the authors analyze the multi-head attention mechanism in on the phenomenon of trust between LLM-droven agents in Multi-Agent System. In this work, trust is evaluated in the light of 6 tust dimensions: factual accuracy, logical consistency, relevance to context, bias, clarity, and quality. The evaluation of the above context is done by prompting LLM. %
In comparison with many other papers, this model takes into consideration some aspects of trust, but this approach is strictly limited to the evaluation of the content of message only.%

One of the key advantages of our model is that it allows for evaluating also agents that trustor has never met before (on the basis of an agent's internal attitude represented by initial levels of competence, benevolence, and integrity). Different solution to this problem was discussed in \cite{liu2013}, where the authors derive the trustworthiness of trustees on the basis of similarity to already known agents (stereotype-based mechanism). This is an interesting approach, but it does not take into consideration internal features of agents (e.g. benevolence). For future work, it would be interesting to adopt some of their ideas. In particular, the mechanism of assigning certain mental states to unknown trustees on the basis of features of already known and similar agents. 

The problem of uncertainty of trust was interestingly developed in \cite{cheng2020,cheng2021}, where the authors use Dempster Schaffer theory to represent the uncertainty of the trustworthiness evaluation. However, the evaluation itself is still reduced to reputation-like parameter.%

Contrasting to the above, the models presented in \cite{delijoo}, which has been later developed in \cite{leeftink2025,lalieu2025}, focus on the accurate representation of the nuances of human-like trust relations; in particular they emphasize the role of multidimensional character of trustworthiness evaluation. They introduce the formalisation of the components of trustworthiness evaluation. In this paper, we developed these models to make it model more accurate and suitable for POSG. Also, the model of dynamics of trustworthiness evaluation introduced in \cite{lalieu2025} was significantly changed: instead of introducing the upper and lower boundaries of the trustee's benevolence, which require additional and often unavailable knowledge, we use Beta update mechanism.

Our model overcomes the main disadvantages of the discussed earlier models, because it preserves the complex multidimensional character of trust. It allows for evaluating agents and tasks independently to make informed trust-based decisions and to dynamically update the agents' behaviour on the basis of previous experience. 
\section{Conclusions and future works}
Trust is, by all means, a crucial element of the society. It is particularly important in the uncertain environment in which a number of agents operate independently and may have different (possibly conflicting) and latent goals. Human agents, in such a situation, collaborate with agents they can trust. The decision whether to trust is rooted in the evaluation of other agents' trustworthiness. As sociological and psychological literature emphasizes, the evaluation of trustworthiness is based on the evaluation of the trustee's competence (or ability), benevolence, and integrity. The main goal of our work was to introduce a trust representation, trust update, and trust-based decision making mechanism for agents in multi agent system. Our key assumption was to build the model on the basis of existing social science theories to make the model as close to human perception of trust as possible. 

In future work, we plan to provide an experimental analysis of our model. Such an analysis should be made on the basis of certain decision situations. As the basic scenario, we plan to model the behaviour of agants in standard trust game \cite{berg1995}, which has been extensively analysed from various points of view.

\bibliographystyle{ACM-Reference-Format} 
\bibliography{references}

\input{supplementary_only}

\end{document}

%% file: macros.tex
\usepackage{xcolor}
\usepackage{amsmath,amsthm,mathtools,bm}
\usepackage{enumitem}

\theoremstyle{plain}
\newtheorem{proposition}{Proposition}
\newtheorem{lemma}[proposition]{Lemma}
\newtheorem{corollary}[proposition]{Corollary}
\theoremstyle{definition}
\newtheorem{assumption}{Assumption}
\theoremstyle{remark}

\DeclareMathOperator{\Var}{Var}
\DeclareMathOperator{\rank}{rank}

\newcommand{\refuse}{\textsf{refuse}}
\newcommand{\fail}{\textsf{fail}}
\newcommand{\suc}{\textsf{success}}
\newcommand{\acc}{\textsf{accept}}
\newcommand{\R}{\mathbb{R}}
\newcommand{\E}{\mathbb{E}}
\newcommand{\Prob}{\mathbb{P}}
\newcommand{\ind}{\mathbf{1}}
\newcommand{\psucc}{p_{\mathrm{succ}}}
\newcommand{\pacc}{p_{\mathrm{acc}}}

\newcommand{\fosd}{\preceq_{\mathrm{st}}}

\newcommand{\sigmoid}{\sigma}
\newcommand{\N}{\mathcal{N}}
\newcommand{\V}{\mathcal{V}}
\newcommand{\C}{\mathcal{C}}
\newcommand{\X}{\mathcal{X}}

\newcommand{\Sspace}{\mathcal{S}}
\newcommand{\Aspace}{\mathcal{A}}
\newcommand{\Ospace}{\mathcal{O}}

\newcommand{\Cov}{\mathrm{Cov}}

%% file: supplementary_only.tex
\twocolumn[
    \begin{center}
        {\Huge\bfseries Supplementary Material}
    \end{center}
    \vspace{1em}
]

\appendix

\section{Proofs of Section~\ref{sec:properties}}
\label{app:monotonicity-proofs}

\subsection{Factorization}

\begin{proof}[Proof of Lemma~\ref{lem:fact}]
By \eqref{eq:acceptanceprob}, $\pacc(i,j,x)$ depends on $\theta_j$ only through $u_j$ and
$b_{ji}$, hence only through $\eta_{ji}$. By \eqref{eq:psucc}, $\psucc(j,x)$ depends on
$\theta_j$ only through $c_j$. Substituting into \eqref{eq:lik} gives the three cases.
\end{proof}

\begin{proof}[Proof of Proposition~\ref{prop:fact}]
By Bayes' rule and Lemma~\ref{lem:fact},
\[
\pi^{t+1}_{ij}(\eta,c)
=\frac{f^{x_t}_{o_t}(\eta)g^{x_t}_{o_t}(c)\,\pi^t_{ij}(\eta)\pi^t_{ij}(c)}
{\left(\int f^{x_t}_{o_t}\,d\pi^t_{ij}\right)\left(\int g^{x_t}_{o_t}\,d\pi^t_{ij}\right)},
\]
the denominator having factorised because the integrand does and the two blocks are
independent under $\pi^t_{ij}$. The right-hand side is a product of a function of
$\eta$ alone and a function of $c$ alone, each normalised, which identifies the two
marginals as stated. The final claim follows by induction on $t$ from
Assumption~\ref{ass:prior}.
\end{proof}

\begin{proof}[Proof of Proposition~\ref{prop:refuse}]
By Proposition~\ref{prop:fact} the competence marginal updates as
$\pi^{t+1}_{ij}(c_j)\propto g^{x_t}_\refuse(c_j)\pi^t_{ij}(c_j)$, and
$g^{x_t}_\refuse\equiv 1$ by Lemma~\ref{lem:fact}; the normalising constant is then $1$.
For $b_{jk}$ with $k\neq i$: the drive$D_j(i,x)$ for a request from $i$ involves
$b_{ji}$ only, so $L_{x_t}$ does not depend on $b_{jk}$, and the same argument applies.
\end{proof}

\begin{proof}[Proof of Proposition~\ref{prop:anc}]
By Proposition~\ref{prop:fact} the acceptance-block marginal after $o_t$ is proportional
to $f^{x_t}_{o_t}(\eta_{ji})\pi^t_{ij}(\eta_{ji})$, and by Lemma~\ref{lem:fact}
$f^{x_t}_\fail=f^{x_t}_\suc=\pacc(i,j,x_t)$: the two outcomes induce the same
reweighting, and it coincides with the reweighting induced by the coarser event $\acc$,
whose likelihood is $\pacc$. For the second claim, iterating the display over $t$ gives
\[
\begin{aligned}
\pi^{T}_{ij}(\eta_{ji})\;\propto{}&\;\pi^0_{ij}(\eta_{ji})
\prod_{t=1}^{T}\sigma\!\left(\beta_A\langle(\varphi_{x_t},1),\eta_{ji}\rangle\right)^{\alpha_t}\\
&{}\times\prod_{t=1}^{T}\left(1-\sigma\!\left(\beta_A\langle(\varphi_{x_t},1),\eta_{ji}\rangle\right)\right)^{1-\alpha_t},
\end{aligned}
\]
which is the posterior of a logistic regression of $\alpha_t$ on the stated design.
\end{proof}

\subsection{Monotonicity}

We condition throughout on the observer's complete pre-outcome information,
including the particular requester, trustee, and task. Conditional
independence below is an assumption about this current conditional belief,
unless persistence follows from Proposition~\ref{prop:fact}. All
conditioning events have positive predictive probability.

\begin{lemma}[Bayesian tilting identity]
\label{lem:tilting-covariance}
Let a current probability measure $\pi$ be updated by a nonnegative
likelihood $W$ with $0<\E_\pi[W]<\infty$. For integrable $F$ with
$\E_\pi[|FW|]<\infty$,
\[
 \E_{\pi^+}[F]-\E_\pi[F]
 =\frac{\Cov_\pi(F,W)}{\E_\pi[W]}.
\]
If $W=w(Z)$ for a nondecreasing scalar function $w$, the updated law of
$Z$ dominates its current law in likelihood-ratio order and hence in
first-order stochastic order. A nonincreasing $w$ reverses the order.
\end{lemma}
\begin{proof}
Bayes' rule gives $\E_{\pi^+}[F]=\E_\pi[FW]/\E_\pi[W]$.
Subtract $\E_\pi[F]$ to obtain the covariance identity. For a scalar
$Z$, the Radon--Nikodym derivative of its updated law relative to its
current law is $w(z)/\E[w(Z)]$. It is nondecreasing when $w$ is nondecreasing,
which is the likelihood-ratio ordering. To verify stochastic dominance
directly, let $Z'$ be an independent copy of $Z$. For any bounded
nondecreasing $f$,
\[
 2\Cov(f(Z),w(Z))
 =\E[(f(Z)-f(Z'))(w(Z)-w(Z'))]\ge0.
\]
The covariance identity now gives the required comparison for every such
$f$, including $f(z)=\ind[z>t]$ for each threshold $t$.
The nonincreasing case is analogous. This argument permits atoms and
likelihoods that vanish on part of the support.
\end{proof}

\paragraph{Proof of Proposition~\ref{prop:score-order}.}
By Proposition~\ref{prop:fact}, either accepted outcome reweights the
acceptance block by $A_x=\sigma(\beta_A D_x)$; refusal reweights it by
$1-A_x$. These are respectively increasing and decreasing functions of
$D_x$. The competence block is reweighted by $S_x$ after success and by
$1-S_x$ after failure. For $r_x\ne0$, these are respectively increasing
and decreasing affine functions of $H_x$. Lemma~\ref{lem:tilting-covariance}
gives the stated first-order stochastic orders (and, in fact, the stronger
likelihood-ratio orders). Since $A_x$ and $S_x$ are increasing functions
of $D_x$ and $H_x$, respectively, they inherit the stochastic orders.
Refusal has
constant competence likelihood. If $r_x=0$, technical success has
probability one, so the competence likelihood is constant on every
possible outcome.\hfill$\square$

\paragraph{Proof of Proposition~\ref{prop:trait-covariance}.}
Block independence makes the competence likelihood $S_x$ after success
and $1-S_x$ after failure. The tilting identity gives
\[
 \Delta_{\suc}\E[C_h]=\frac{\Cov(C_h,S_x)}{s_x},\qquad
 \Delta_{\fail}\E[C_h]=-\frac{\Cov(C_h,S_x)}{1-s_x}.
\]
Since $S_x=(1-\omega_x^\top r_x)/2+\omega_x^\top C/2$,
\[
 \Cov(C_h,S_x)
 =\frac12\sum_g\omega_{xg}\Cov(C_h,C_g)
 =\frac12(\Sigma\omega_x)_h.
\]
The acceptance block is reweighted by $A_x$ after either accepted outcome
and by $1-A_x$ after refusal, giving its two formulas by the same lemma.
For another nonzero-requirement task $y$, the exact change is
\begin{equation}\label{eq:cross-task-monotonicity}
 \Delta_{\suc}\E[S_y]
 =\frac{\Cov(S_y,S_x)}{s_x}
 =\frac{\omega_y^\top\Sigma\omega_x}{4s_x}.
\end{equation}
All denominators are positive on the stated events, proving the necessary
and sufficient mean-direction conditions. A zero-requirement task has
constant technical-success probability one and is unaffected.
Finally, applying the tilting identity to $F=\ind[C_h>z]$ gives
\[
 \Prob(C_h>z\mid\suc)-\Prob(C_h>z)
 =\frac{\Cov(\ind[C_h>z],S_x)}{s_x}.
\]
The definition of first-order stochastic dominance yields the threshold
criterion following the proposition. Replacing $S_x$ by $1-S_x$ reverses
the sign for failure; using $A_x$ and $1-A_x$ gives the corresponding
acceptance-trait criteria.
\hfill$\square$

\section{Proofs of Section~\ref{sec:dynamics}}

\subsection{Identifiability of the Interaction Model}
For a request type $a=(k,x)$, write
\[
 \begin{aligned}
 A_a(\theta)&=\sigma(\beta_A\phi_a^\top\eta),
 &\phi_a&=(q_x,e_k),\\
 S_a(\theta)&=\frac{1+\omega_x^\top c-\omega_x^\top r_x}{2},
 &p_a(\theta)&=(1-A_a,A_a(1-S_a),A_aS_a).
 \end{aligned}
\]
The rows of a matrix $F_{\mathcal R}$ are $\phi_a^\top$, $a\in\mathcal R$;
those of $W_{\mathcal R}$ are $\omega_x^\top$, $(k,x)\in\mathcal R$.
Every task has $r_x\ne0$ as required in the model.

\begin{lemma}[Exact observational equivalence]\label{lem:learning-identifiability}
Two types $\theta=(\eta,c)$ and $\theta'=(\eta',c')$ have the same outcome laws
on a request set $\mathcal R$ if and only if
\[
 F_{\mathcal R}(\eta-\eta')=0,
 \qquad W_{\mathcal R}(c-c')=0.
\]
Consequently, full column rank of both matrices is necessary and sufficient
for identification of every interior type from these laws.
\end{lemma}
\begin{proof}
The refusal probability determines $A_a=1-p_a(\refuse)$. This is strictly
between zero and one for finite $\beta_A$, so the injectivity of the logistic
function determines $\phi_a^\top\eta$. Furthermore,
\[
 S_a=\frac{p_a(\suc)}{p_a(\fail)+p_a(\suc)}
\]
determines $\omega_x^\top c$, because $\omega_x^\top r_x$ is known. Equality
of the laws therefore implies the two linear equations, and their converse
follows by substitution. If a matrix has a nonzero kernel direction, every
interior type permits a sufficiently small nonzero perturbation along that
direction within $\Theta$ with exactly the same laws. If both kernels are
zero, the equations imply $\theta=\theta'$.
\end{proof}

No separate acceptance-frequency assumption is needed here. On the compact
value and benevolence ranges,
$A_a(\theta)\ge\sigma(-\beta_A(d+1))>0$. Infinitely recurring requests
therefore produce infinitely many accepted trials, and positive request
frequencies produce positive accepted frequencies almost surely.

There is a useful equivalent form of the acceptance rank test. Every
requester $k\in K$ must occur. Choose one reference task $x_k$ for each such
requester. Then
\[
 \rank F_{\mathcal R}=d+|K|
 \quad\Longleftrightarrow\quad
 \operatorname{span}\{q_x-q_{x_k}:(k,x)\in\mathcal R\}=\R^d.
\]
Indeed, the reference rows give the $|K|$ requester coordinates, and subtracting
one reference row from the other rows for its requester leaves
$(q_x-q_{x_k},0)$. Thus, for one requester the value vectors must \emph{affinely}
span $\R^d$: linear span of the $q_x$ alone is not enough to separate values
from the benevolence intercept. For example, repeating one scalar value
impact $q_x=1$ only identifies $u_j+b_{ji}$, not its two summands. Similarly,
if every task has the same competence-weight vector, only its weighted
competence is identified, however much their requirement magnitudes vary.

\subsection{Proof of the Learning Proposition}
We give a fixed-true-parameter proof rather than invoke an almost-everywhere
Bayesian consistency statement. In particular, the positive interior
densities of all proper product-Beta priors satisfy the prior assumption;
they need not be bounded at the boundary. Only the true type is required to
be interior.

\begin{proof}[Proof of Proposition~\ref{prop:learning}]
Write $\mathcal D$ for the catalogue. The count $N_a(t)$ records observations
of request type $a$, and $N_{a,o}(t)$ records its outcomes $o$. Since the request
is chosen before its outcome and its conditional outcome law is
$p_a(\theta^\star)$, the strong law for bounded martingale differences,
applied at successive occurrences of $a$, gives
\[
 \widehat p_{a,t}(o):=\frac{N_{a,o}(t)}{N_a(t)}
 \longrightarrow p_a(\theta^\star)(o)
 \quad\text{on }\{N_a(t)\to\infty\}.
\]
One can equivalently pre-generate an independent sequence of outcomes with
law $p_a(\theta^\star)$ for each catalogue entry, consuming its next outcome
whenever that entry is selected. Adaptivity does not change the strong law
on the event that this sequence is consumed infinitely often. We work on
the probability-one event where all these limits hold.

Write $p_a^\star=p_a(\theta^\star)$. Its three entries are positive: the
acceptance probability is strictly between zero and one, and an interior
competence vector gives $0<S_a(\theta^\star)<1$. The posterior likelihood
ratio is
\[
 R_t(\theta)=\prod_{a\in\mathcal D}\prod_o
 \left(\frac{p_a(\theta)(o)}{p_a^\star(o)}\right)^{N_{a,o}(t)}.
\]
For $a\in\mathcal R_\infty$, the empirical outcome frequencies converge
uniformly over this finite set. Set
\[
 d_t=\max_{a\in\mathcal R_\infty,o}
 \left|\frac{\widehat p_{a,t}(o)}{p_a^\star(o)}-1\right|\longrightarrow0.
\]
Since $\log p_a(\theta)(o)\le0$, for all $\theta$ and sufficiently large $t$,
\begin{align*}
 \sum_o\widehat p_{a,t}(o)\log\frac{p_a(\theta)(o)}{p_a^\star(o)}
 &\le -(1-d_t)\operatorname{KL}(p_a^\star\Vert p_a(\theta))
       +2d_t\log3.
\end{align*}
This bound also holds with value $-\infty$ where a predicted probability
vanishes, so no uniform positivity assumption on the entire parameter
space is needed.

Suppose both rank conditions hold. For any neighbourhood $U$ of
$\theta^\star$, compactness and Lemma~\ref{lem:learning-identifiability} give
\[
 k_U:=\inf_{\theta\notin U}
 \sum_{a\in\mathcal R_\infty}
 \operatorname{KL}(p_a^\star\Vert p_a(\theta))>0.
\]
The sum is lower semicontinuous, and its only zero is $\theta^\star$.
Regular recurrence gives an eventually positive lower bound $\kappa$ on
$N_a(t)/t$ for every $a\in\mathcal R_\infty$. The finitely occurring request
types contribute a uniformly bounded-above, history-dependent term to
$\log R_t$. The preceding inequality consequently gives a constant $c_U>0$
with
\[
 \sup_{\theta\notin U}R_t(\theta)\le\exp(-c_Ut)
\]
for all sufficiently large $t$. Constants and starting times may depend on
the realised recurrence frequencies.

For the denominator, continuity and positivity of the finitely many
$p_a^\star(o)$ give a ball $B\subseteq\Theta$ about $\theta^\star$ such that
$p_a(\theta)(o)/p_a^\star(o)\ge e^{-c_U/2}$ for all $a,o$ and $\theta\in B$.
Its prior mass is positive. Therefore
\[
 \pi_t(U^c)
 =\frac{\int_{U^c}R_t\,d\pi_0}{\int R_t\,d\pi_0}
 \le \frac{e^{-c_Ut/2}}{\pi_0(B)}\longrightarrow0.
\]
A countable neighbourhood base proves weak concentration and the stated
exponential decay.

Conversely, suppose one rank condition fails. There is a nonzero vector $h$
in the corresponding joint kernel, so that
$p_a(\theta+h)=p_a(\theta)$ for every recurrent request, whenever both types
belong to $\Theta$. Scale $h$ sufficiently small and choose an open ball $B$
around $\theta^\star$ such that $B$ and $B+h$ have disjoint closures in the
interior of $\Theta$. Let $T$ be the last occurrence of any non-recurrent
request. The density $f_T$ of $\pi_T$ is positive and continuous on both
closures; hence
\[
 c:=\inf_{\theta\in\overline B}
       \frac{f_T(\theta+h)}{f_T(\theta)}>0.
\]
Every subsequent likelihood has equal values at $\theta$ and $\theta+h$.
Translation preserves Lebesgue measure, so for every $t\ge T$,
\[
 \pi_t(B+h)\ge c\,\pi_t(B).
\]
Concentration at $\theta^\star$ would force the right-hand side to tend to
$c$ while the left-hand side tends to zero, a contradiction. This also shows
why finitely many earlier distinguishing observations cannot remove a
continuum of indistinguishable interior alternatives. The proof applies to
each realised recurrent set; there are only finitely many such sets.
\end{proof}

\subsection{Integrity Limits and Their Interpretation}
\begin{proof}[Proof of Corollary~\ref{cor:integrity-learning}]
All value coordinates lie in $[0,1]$. Weak concentration of the value
marginal therefore implies convergence of its first and second moments to
$u_{j\nu}^\star$ and $(u_{j\nu}^\star)^2$, respectively; every variance tends
to zero. Since the salience weights are nonnegative and sum to one,
\[
 0\le 1-I_i^{\mathrm{int},t}(j;x)
 =4\sum_\nu\chi_{x\nu}\Var_i^t(U_{j\nu})
 \le4\max_\nu\Var_i^t(U_{j\nu})\longrightarrow0.
\]
This bound is uniform over all $q_x\ne0$, including changing tasks. For a
fixed $x$, a finite nonnegative weighted sum tends to zero if and only if
every term with a positive fixed weight tends to zero, proving the exact
criterion.
\end{proof}

In the joint Bayesian setting of Proposition~\ref{prop:infinite-history},
posterior first and second moments converge even without identification.
Consequently, for every \emph{fixed} task $x$,
\begin{equation}\label{eq:integrity-general-limit}
 I_i^{\mathrm{int},t}(j;x)\longrightarrow
 1-4\sum_\nu\chi_{x\nu}
       \Var(U_{j\nu}\mid\mathscr H_\infty).
\end{equation}
The limit exists almost surely, but may be random and smaller than one.
It equals one almost surely precisely when every value coordinate relevant
to $x$ is measurable from the infinite history. In particular, identifying
competence and all benevolence coordinates is not necessary for integrity
convergence to one; identifying the relevant values suffices. Under
misspecification, concentration at incorrect values can also give a score
near one, so predictive fit remains essential to its interpretation.

Neither a variance nor the integrity score need move monotonically along
every history. However, conditional expected integrity for a fixed task is
nondecreasing under the joint model. The conditional variance identity gives
\[
 \begin{aligned}
 &\E[\Var(U_{j\nu}\mid\mathscr H_{t+1})\mid\mathscr H_t]\\
 &\quad=\Var(U_{j\nu}\mid\mathscr H_t)
 -\Var(\E[U_{j\nu}\mid\mathscr H_{t+1}]\mid\mathscr H_t).
 \end{aligned}
\]
Thus fixed-task integrity is a bounded submartingale. For varying tasks and
nonzero limiting variances, convergence need not hold: alternating salience
weights can alternate between different limiting values. The uniform
convergence to one under value consistency avoids this issue. A stable
non-degenerate acceptance probability is also entirely compatible with
integrity tending to one: this score quantifies uncertainty about the stable
value profile, not the absence of stochastic choices.

\subsection{The Moment Projection and Its Boundary Cases}
Write $Z=(Z_1,\ldots,Z_p)\in[0,1]^p$ for the rescaled latent vector. For any
law $\mu$, let $m_\ell=\E_\mu[Z_\ell]$ and
$v_\ell=\Var_\mu(Z_\ell)$. The admissible moment region is
\[
 0\le m_\ell\le1,
 \qquad 0\le v_\ell\le m_\ell(1-m_\ell).
\]
A \emph{proper} Beta marginal with positive finite parameters has these
moments if and only if
$0<m_\ell<1$ and $0<v_\ell<m_\ell(1-m_\ell)$. Its parameters are uniquely
\[
 \lambda_\ell=\frac{m_\ell(1-m_\ell)}{v_\ell}-1,
 \qquad a_\ell=m_\ell\lambda_\ell,
 \qquad b_\ell=(1-m_\ell)\lambda_\ell.
\]
The necessity follows from the Beta mean and variance formulas, and
substitution proves sufficiency and uniqueness. To make the projection
well-defined for all limits, use $\delta_{m_\ell}$ when $v_\ell=0$, and
$(1-m_\ell)\delta_0+m_\ell\delta_1$ when
$v_\ell=m_\ell(1-m_\ell)>0$. The latter is the weak limit as
$\lambda_\ell\downarrow0$; the former follows as concentration increases
or the mean approaches an endpoint. Let $\mathcal P\mu$ be the product of
these marginal laws. No cross-coordinate covariance is preserved in general.
Returning to $b=2Z^b-1$ preserves equality of its mean and variance as well,
since its variance is $4\Var(Z^b)$.

\begin{proof}[Proof of Proposition~\ref{prop:projection-learning}]
Moment preservation follows from the construction, including its boundary
cases. For every fixed $z^\star\in[0,1]^p$,
\begin{equation}\label{eq:projection-mse}
 \int\|z-z^\star\|_2^2\,d\mathcal P\mu(z)
 =\sum_{\ell=1}^p\bigl(v_\ell+(m_\ell-z_\ell^\star)^2\bigr)
 =\int\|z-z^\star\|_2^2\,d\mu(z).
\end{equation}
On this compact space, weak concentration at $z^\star$ is equivalent to
this integral tending to zero: one implication is convergence of integrals
of bounded continuous functions, and the other is Markov's inequality
outside any ball about $z^\star$. Applying the identity to $\pi_t$ proves
both directions of the concentration equivalence. Equivalently, the
projection preserves the squared Wasserstein distance to every point mass.

For the more general continuity claim, weak convergence of $\pi_t$ implies
convergence of all marginal first and second moments. For an interior moment
pair the Beta parameters converge continuously. When the limiting variance
is zero, the preceding concentration argument gives $\delta_m$. At maximal
variance with $0<m<1$, concentration parameters tend to zero, and the
endpoint Bernoulli law with mean $m$ is the weak limit. For example, its positive
integer moments all tend to the mean because
$(a)_r/(a+b)_r\to m$ for every $r\ge1$; polynomials determine measures on
$[0,1]$. Means tending to zero or one force the corresponding endpoint point
mass irrespective of the variance sequence. Each marginal therefore
converges to the specified projection of its limiting moment pair. The
finite products converge weakly, which proves
$\mathcal P\pi_t\Rightarrow\mathcal P\pi_\infty$.
\end{proof}